%% file: iclr2027_conference.tex
\documentclass{article} 
\usepackage{iclr2027_conference,times}

\input{math_commands.tex}

\usepackage{hyperref}
\usepackage{url}
\usepackage{booktabs}
\usepackage{graphicx}
\usepackage{subcaption}
\usepackage{xcolor}
\usepackage{colortbl}
\usepackage{float}
\usepackage{hyperref}
\usepackage{tabularx}

\title{AlterVLA: A Vision-Language-Action Model with Latent Temporal Change Prediction for Autonomous Driving}

\author{
Yihuan Wang$^{1,2,3}$ \quad
Zhiqi Xia$^{3,4}$ \quad
Zihe Wang$^{1,2}$ \quad
Yuqi Fan$^{1,2}$ \\
Junjie Yao$^{3}$ \quad
Congliang Li$^{3}$ \quad
Chao Lu$^{3}$ \quad
Huanran Wang$^{3}$ \\
Haiyang Yu$^{1,2}$ \quad
Zhiyong Cui$^{1,2}$\thanks{Corresponding author.} \\[4pt]
$^{1}$School of Transportation Science and Engineering,
Beihang University \\
$^{2}$State Key Laboratory of Intelligent Transportation System \\
$^{3}$Hello Robotaxi \\
$^{4}$School of Remote Sensing and Information Engineering,
Wuhan University \\[3pt]
\texttt{\{yhuanwang,zhiyongc\}@buaa.edu.cn}
}

\iclrfinalcopy 
\begin{document}

\maketitle

\begin{abstract}
Anticipating scene evolution can improve autonomous
driving, but predicting complete future representations
may devote modeling capacity to visual content already
available in current observations.
We introduce AlterVLA, a vision-language-action framework that uses compact, multi-horizon change tokens to focus foresight on scene evolution and provide complementary information for trajectory planning. Learning these representations in the pretrained model's own visual space avoids reliance on an external visual teacher. Predicted changes serve as direct planning conditions within a shared backbone, enabling continuous trajectory generation through a lightweight head without requiring future observations at inference. We further fine-tune AlterVLA with reinforcement learning to optimize safety, progress, and comfort beyond trajectory imitation. Accordingly, a four-stage training pipeline is developed
to bridge future-supervised foresight and deployable planning.
The planning interface is first learned with oracle changes
and then preserved when predicted changes are introduced,
before the policy is refined through reinforcement learning.
Using a single front-view camera, AlterVLA achieves
88.53 PDMS on NAVSIM v1 and 87.82 EPDMS on NAVSIM v2
under supervised fine-tuning.
With reinforcement fine-tuning, it achieves
90.94 PDMS on NAVSIM v1. Ablations show that temporal-change conditioning
outperforms full-state prediction and the no-change
baseline in PDMS. 
\end{abstract}

\begin{figure}[H]
    \centering

    \begin{minipage}[b]{0.65\linewidth}
        \centering
        \includegraphics[width=\linewidth]
        {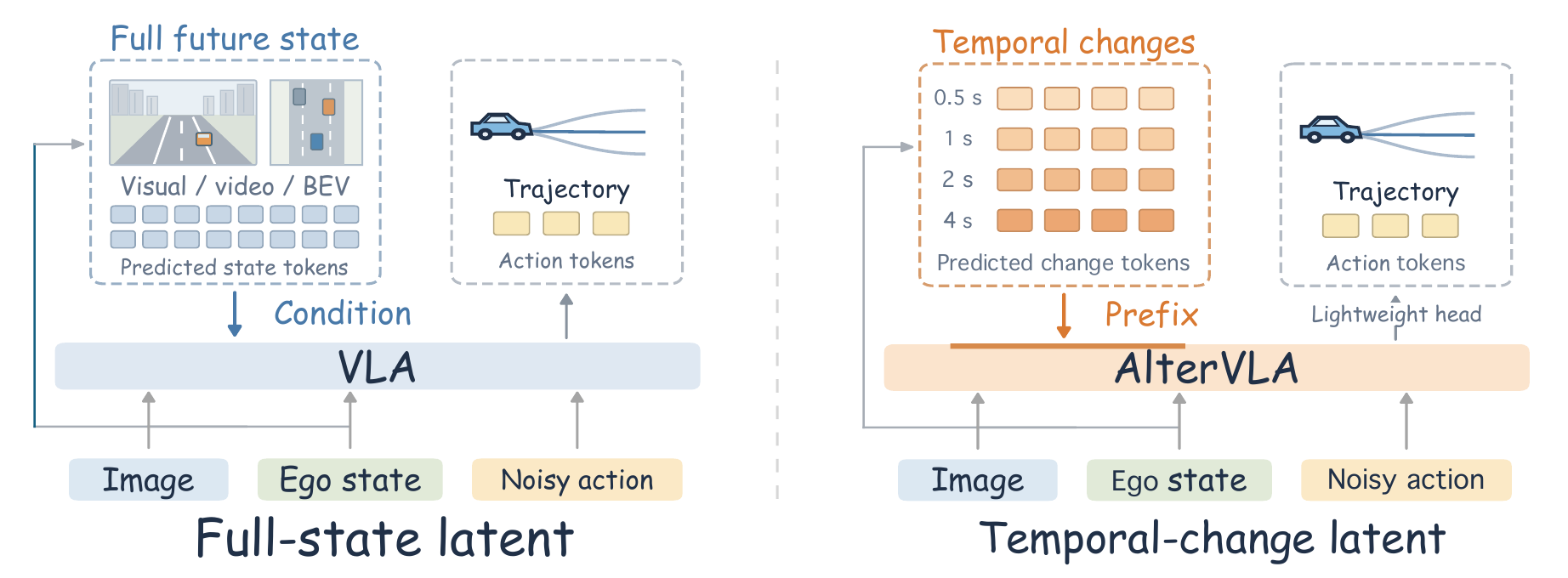}

        \vspace{3pt}
        {\small (a) Foresight comparison.}
    \end{minipage}
    \hfill
    \begin{minipage}[b]{0.33\linewidth}
        \centering
        \includegraphics[width=\linewidth]
        {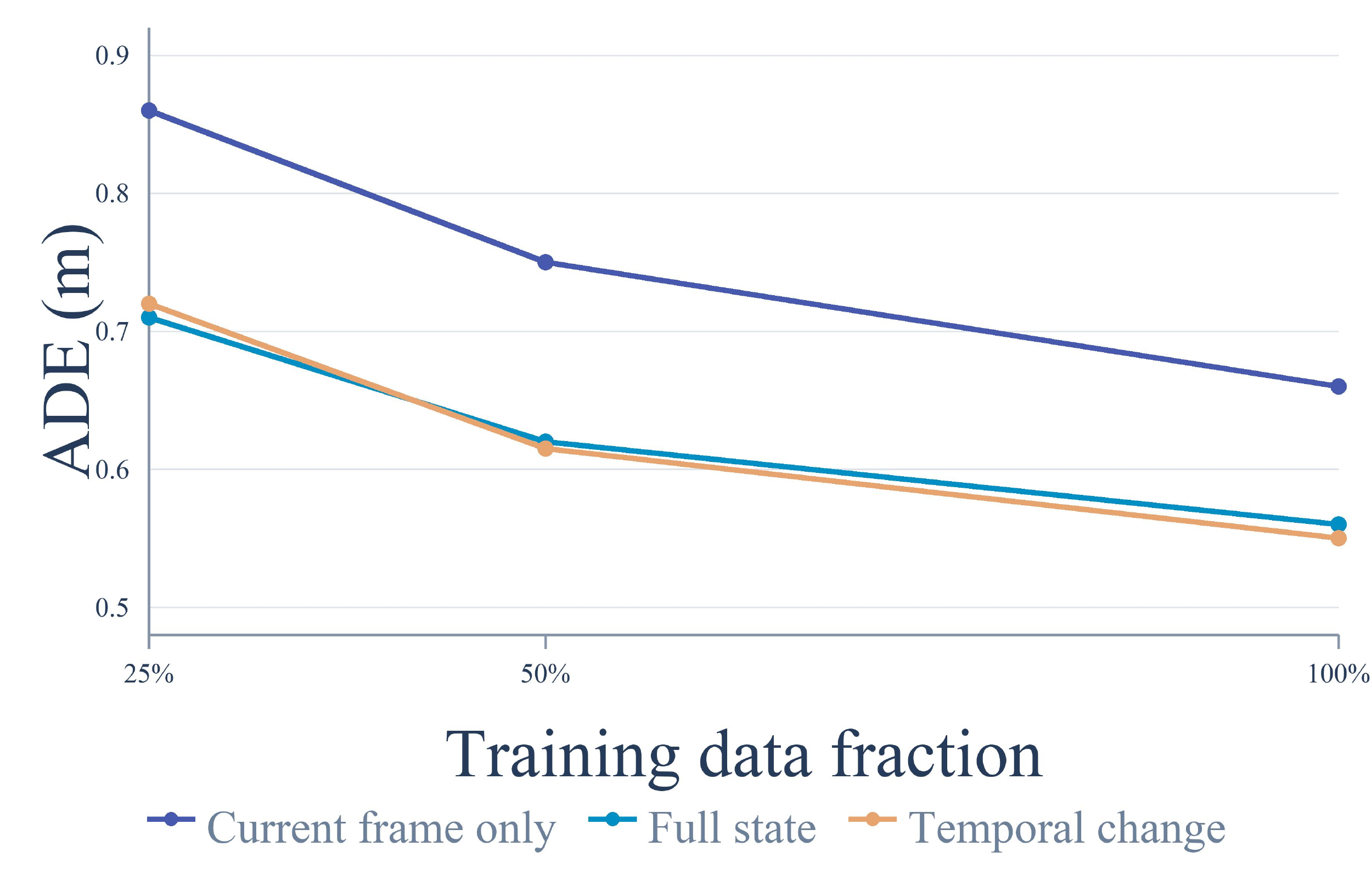}

        \vspace{3pt}
        {\small (b) ADE across training data scales.}
    \end{minipage}

    \caption{
    \textbf{Full-state versus temporal-change foresight.}
    (a) Full-state foresight uses predicted future visual,
    video, or BEV representations as planning conditions.
    AlterVLA instead predicts multi-horizon temporal
    change tokens and incorporates them into the VLA
    prefix to guide trajectory generation through
    a lightweight head.
    (b) Illustrative ADE comparison across training
    data fractions, where lower ADE indicates closer
    agreement with ground-truth trajectories.
    The temporal-change curve lies below the
    current-only baseline at all shown scales and
    below full-state prediction at 50\% and 100\%
    of the training data.
    }
    \label{fig:foresight_comparison}
\end{figure}

\section{Introduction}

End-to-end autonomous driving has progressed from
specialized perception and planning networks toward
policies built on pretrained vision-language models.
Vision-language-action (VLA) models extend this
development by connecting visual understanding
with trajectory generation~\citep{zhou2026autovla,
huang2026mindvla}.
Recent driving world and action models further
incorporate future prediction as auxiliary supervision
or an explicit planning condition~\citep{li2025enhancingendtoendautonomousdriving,
xie2026flare, hong2026drivefuture}.
These advances highlight the importance of representing
future scene evolution and integrating it into
continuous trajectory generation.

Future observations contain both shared scene content
and temporal changes.
When the planner already receives current visual
representations, predicting complete future states
may repeatedly model information that is already
available.
Visual changes caused by ego motion and surrounding
agents provide complementary cues about scene evolution.
Recent residual and visual-update modeling approaches
suggest that these changes can be represented
compactly~\citep{zhang2026learning, wang2026deltav}.
This motivates learning temporal changes in the
native visual feature space of a driving VLA
and using them to guide action generation.

To this end, AlterVLA learns temporal change tokens
from differences between current and future Qwen
visual features (Figure ~\ref{fig:foresight_comparison}).
The same frozen visual encoder provides current
perception and future supervision, avoiding an
additional visual teacher or video-generation model.
Changes are modeled at 0.5, 1, 2, and 4 seconds,
preserving information about multiple future horizons.
A staged procedure first trains the planner with
oracle change codes extracted from future observations.
A predictor then learns to reproduce these codes
from current visual and ego information, preserving
the planning interface without requiring future
images at deployment.

Predicted changes serve as direct planning conditions,
extending their role beyond auxiliary training targets.
AlterVLA incorporates change tokens into the Qwen
prefix alongside current visual and ego-state tokens.
The shared backbone processes this prefix together
with noisy action tokens, allowing future-change
information to condition each denoising iteration.
A lightweight head predicts clean trajectories,
which DPM-Solver++ uses for iterative sampling.
This design connects native visual change modeling
with continuous action generation.
Experiments on NAVSIM demonstrate strong planning
performance before reinforcement learning and
support the benefit of multi-horizon change conditioning.

The main contributions are summarized as follows:
\begin{itemize}

    \item We propose \textbf{AlterVLA}, which introduces
    multi-horizon temporal change tokens to represent
    scene evolution in the native visual space of
    a driving VLM.
    Predicted from current observations and ego information,
    these tokens provide explicit planning foresight
    without an additional visual teacher.

    \item We develop \textbf{horizon-aware change conditioning}
    that incorporates predicted change tokens into
    the foundation model prefix with their temporal identities.
    The shared backbone processes change and noisy
    action tokens together, directly conditioning
    trajectory denoising without a separate DiT planner.

    \item AlterVLA achieves
    \textbf{88.53 PDMS} on NAVSIM v1 and
    \textbf{87.82 EPDMS} on NAVSIM v2 under SFT,
    leading the listed SFT-based VLM methods on v1.
    Reinforcement fine-tuning increases v1 PDMS
    to \textbf{90.94}.
    Ablations show a \textbf{2.26-point PDMS gain}
    from multi-horizon temporal change conditioning.

\end{itemize}

\section{Related Work}

\paragraph{Vision-Language-Action Models for Autonomous Driving.}
The application of vision-language models to autonomous driving has gradually progressed from scene understanding to direct action generation. Early methods use large language models to generate scene descriptions, driving explanations, and high-level decisions, improving the semantic understanding and interpretability of driving systems~\citep{xu2024drivegpt4, sima2024drivelm, jiang2026senna}. Subsequent approaches connect visual-language reasoning with low-level control through separate perception, reasoning, and planning modules~\citep{fu2025orion, yang2026drivemoe, xiong2026recogdrive}. More recent Vision-Language-Action models directly map visual observations, navigation instructions, and vehicle states to executable trajectories. AutoVLA represents trajectories as discrete action tokens for autoregressive generation~\citep{zhou2026autovla}, while diffusion and flow matching methods model continuous trajectory distributions~\citep{jiang2025diffvla, xiong2026recogdrive}. Recent unified architectures further process visual, language, ego state, and continuous action tokens within a shared backbone, enabling semantic understanding and trajectory generation through a common representation~\citep{huang2026mindvla, ma2026internvla}.

\paragraph{Latent Foresight in World and Action Models.}
World models provide future information for decision making by predicting how observations or latent states evolve over time. Early approaches mainly generate future images, videos, occupancy states, or discrete visual tokens for simulation and data synthesis~\citep{hu2023gaia,chen2025drivinggpt, zhang2024copilot4d}. More recent methods perform future prediction in latent space and use the predicted representations to improve planning. LAW, FLARE, DriveVLA-W0, and LVDrive predict future latent or visual representations as auxiliary supervision for learning scene dynamics~\citep{li2025enhancing, xie2026flare, ICLR2026_0d70423f, mei2026lvdrive}. DriveFuture, DriveWorld-VLA, DriveLaW, and related approaches further use predicted future states as direct conditions for trajectory generation~\citep{hong2026drivefuture, liu2026driveworld, xia2026drivelaw}. Another line of research represents temporal evolution through changes rather than complete future states. RLA-WM learns residual latent actions from differences between current and future DINO features for world modeling and policy learning~\citep{zhang2026learning}, while DeltaV models intermediate visual reasoning through compact visual updates instead of repeatedly generating complete visual states~\citep{wang2026deltav}.

\section{Methodology}
\label{sec:methodology}

\begin{figure}[t]
    \centering
    \begin{minipage}[t]{0.5\linewidth}
        \centering
        \vspace{0pt}
        \includegraphics[width=0.98\linewidth]
        {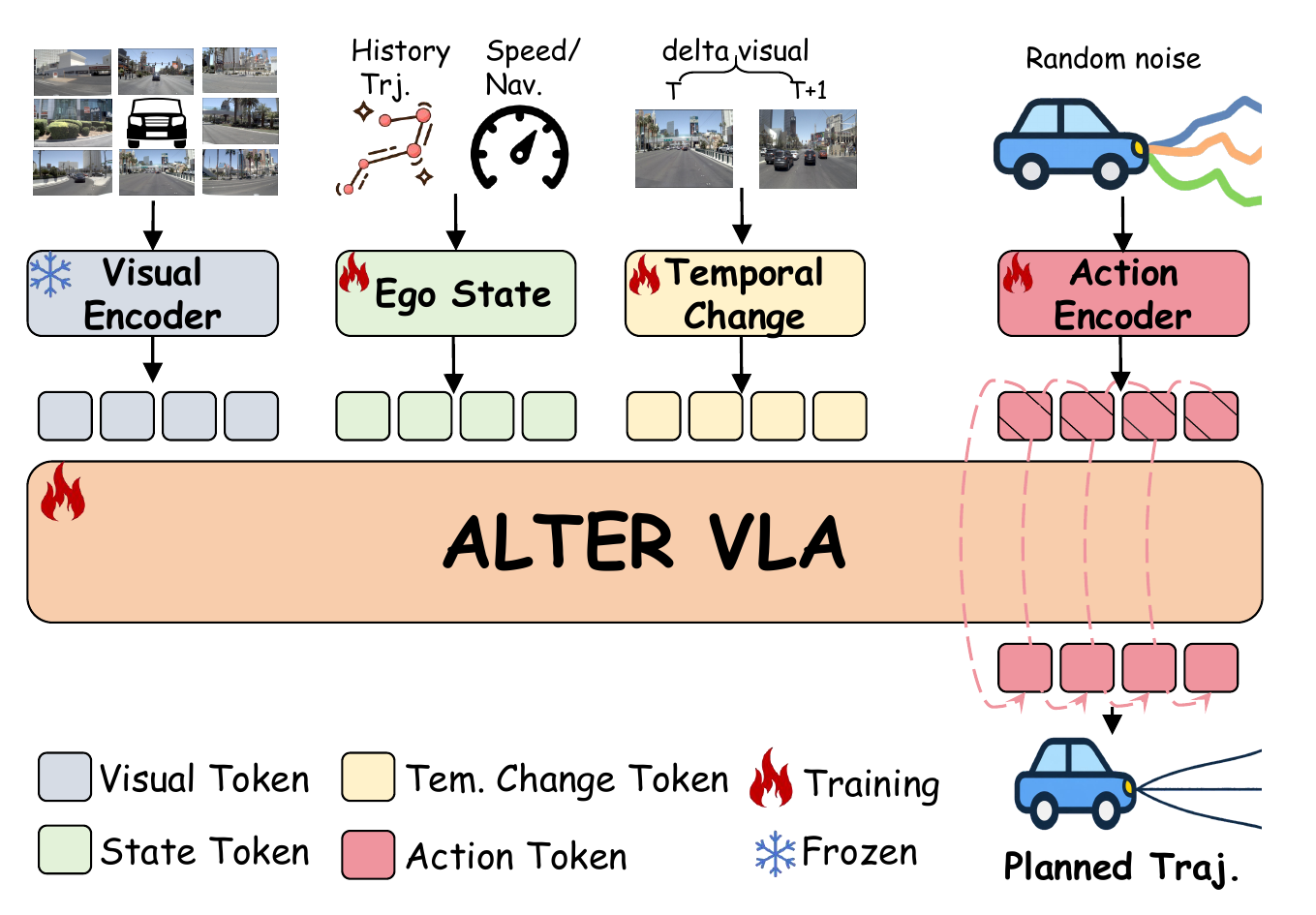}

        \smallskip
        {\small (a) Overall framework of AlterVLA.}
    \end{minipage}%
    \begin{minipage}[t]{0.5\linewidth}
        \centering
        \vspace{0pt}
        \includegraphics[width=0.98\linewidth]
        {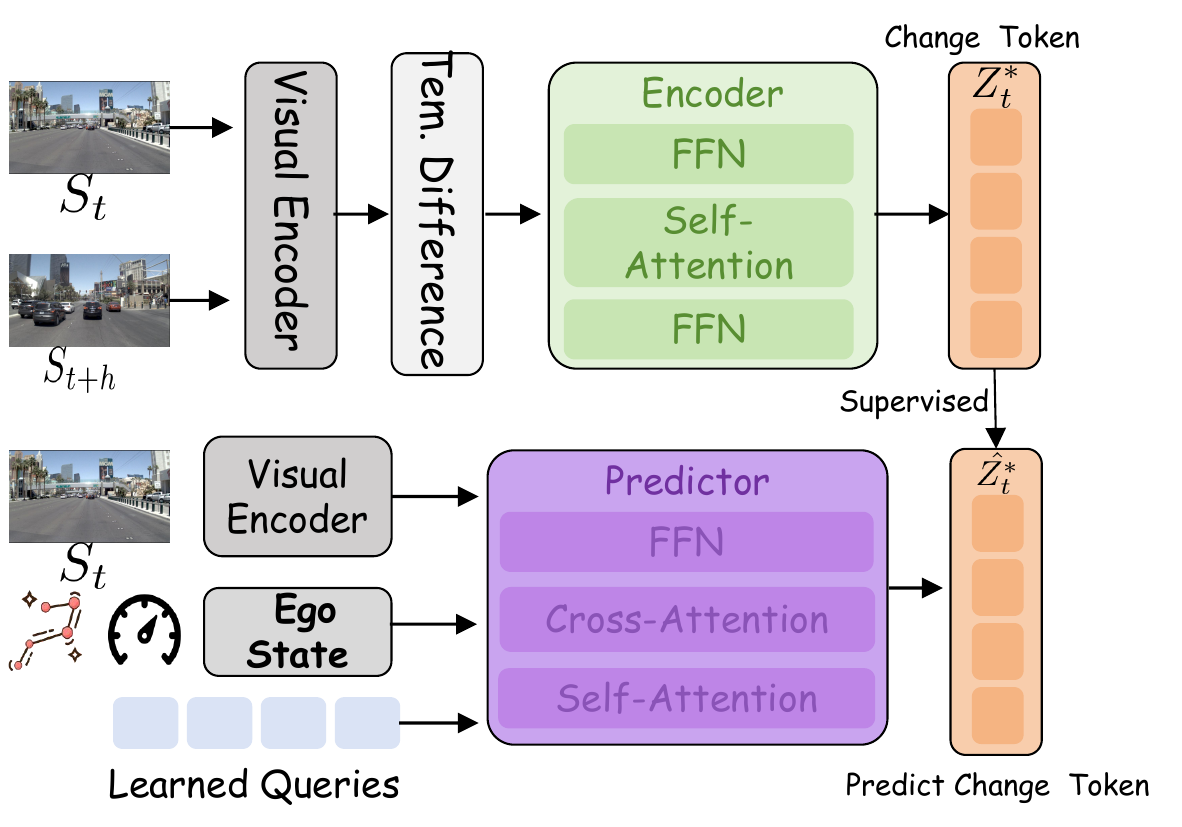}

        \smallskip
        {\small (b) Temporal change representation
        and prediction.}
    \end{minipage}

    \caption{
    Overview of AlterVLA.
    (a) Predicted change tokens enter the VLA prefix
    alongside current visual and ego-state tokens
    to condition trajectory denoising.
    (b) Compact change codes are learned from
    current-to-future visual feature differences
    and predicted from current observations
    and ego information.
    }
    \label{fig:framework}
\end{figure}

AlterVLA uses predicted temporal changes as explicit
conditions for continuous trajectory planning
(Figure~\ref{fig:framework}).
Its design connects a compact representation of
multi-horizon change, a predictor that estimates
this representation from current inputs, and a
shared backbone that uses the predicted changes
during action denoising.

Given a current front-view image $I_t$, ego history,
vehicle dynamics, and a navigation command,
the policy predicts eight waypoints spanning
four seconds.
Each waypoint contains an ego-frame position
and heading.
A frozen visual encoder extracts features
$\mathbf{S}_t=V(I_t)$.
Future observations provide supervision during
training and are unavailable at deployment.

\subsection{Multi-Horizon Latent Change Representation}
\label{sec:change_representation}

The current visual representation already provides
the planner with scene context.
We construct additional foresight around how this
context changes over time.
Current and future observations are encoded by
the same frozen visual encoder, providing a
common feature space for learning temporal
changes without an additional visual teacher.

For each future horizon
$h\in\mathcal{H}=\{0.5,1,2,4\}$ seconds,
a shared normalization module $\mathcal{N}$
defines a current-relative feature difference.
A change encoder compresses this difference
into an oracle code:
\begin{equation}
    \Delta_{t,h}
    =
    \mathcal{N}(\mathbf{S}_{t+h})
    -
    \mathcal{N}(\mathbf{S}_t),
    \qquad
    \mathbf{Z}_{t,h}^{*}
    =
    E_{\phi}(\Delta_{t,h}).
    \label{eq:change_code}
\end{equation}
All horizons share the same current reference
and encoder.
The resulting codes describe changes at
different temporal distances without recursively
predicting intermediate states.

Following residual latent encoding~\citep{zhang2026learning},
the encoder jointly processes feature differences
and learnable tokens through self-attention.
The learned-token outputs form the compact code.
A decoder $D_{\psi}$ reconstructs future visual
features from the current features and this code.
The representation objective
$\mathcal{L}_{\mathrm{repr}}$ combines mean absolute
and mean squared reconstruction errors,
averaged over future horizons.

Providing current features to the decoder
encourages the code to retain information needed
to explain the future given the present.
Full future features supervise representation
learning, while the compact change codes form
the interface to planning.
Encoder and decoder configurations are provided
in the appendix.

\subsection{Predicting Change from Current Observations}
\label{sec:change_prediction}

At deployment, the observations used to construct
oracle change codes are unavailable.
The predictor must supply compatible codes
using information available at the current
decision step.
It reads current visual features $\mathbf{S}_t$,
compressed visual tokens $\mathbf{V}_t$,
and context tokens $\mathbf{C}_t$ encoding
ego history, vehicle dynamics, and navigation.
Horizon-specific query banks predict the
corresponding future change codes.

Training aligns predictions with both the oracle
codes and the future features they represent:
\begin{equation}
\begin{aligned}
    \widehat{\mathbf{Z}}_t
    &=
    P_{\eta}(\mathbf{S}_t,\mathbf{V}_t,\mathbf{C}_t),
    \\
    \mathcal{L}_{\mathrm{pred}}
    &=
    \operatorname{SmoothL1}
    \left(
        \widehat{\mathbf{Z}}_t,
        \operatorname{sg}(\mathbf{Z}_t^{*})
    \right)
    \\
    &\quad+
    \frac{1}{|\mathcal{H}|}
    \sum_{h\in\mathcal{H}}
    \operatorname{MAE}
    \left(
        D_{\psi}(\mathbf{S}_t,
                  \widehat{\mathbf{Z}}_{t,h}),
        \mathbf{S}_{t+h}
    \right),
\end{aligned}
\label{eq:change_prediction}
\end{equation}
where $\operatorname{sg}$ denotes stop-gradient
and $\mathbf{Z}_t^{*}$ collects the oracle codes
across horizons.

Latent matching aligns predictions with the
code space used by the planner.
Reconstruction additionally constrains what
the predicted codes imply about future
visual features.
The decoder remains frozen, but gradients
through its predicted-code input update
the predictor.
At inference, predicted codes replace oracle
codes at the same planning interface,
and the reconstruction decoder is discarded.

\begin{figure}[t]
    \centering
    \includegraphics[width=\linewidth]
    {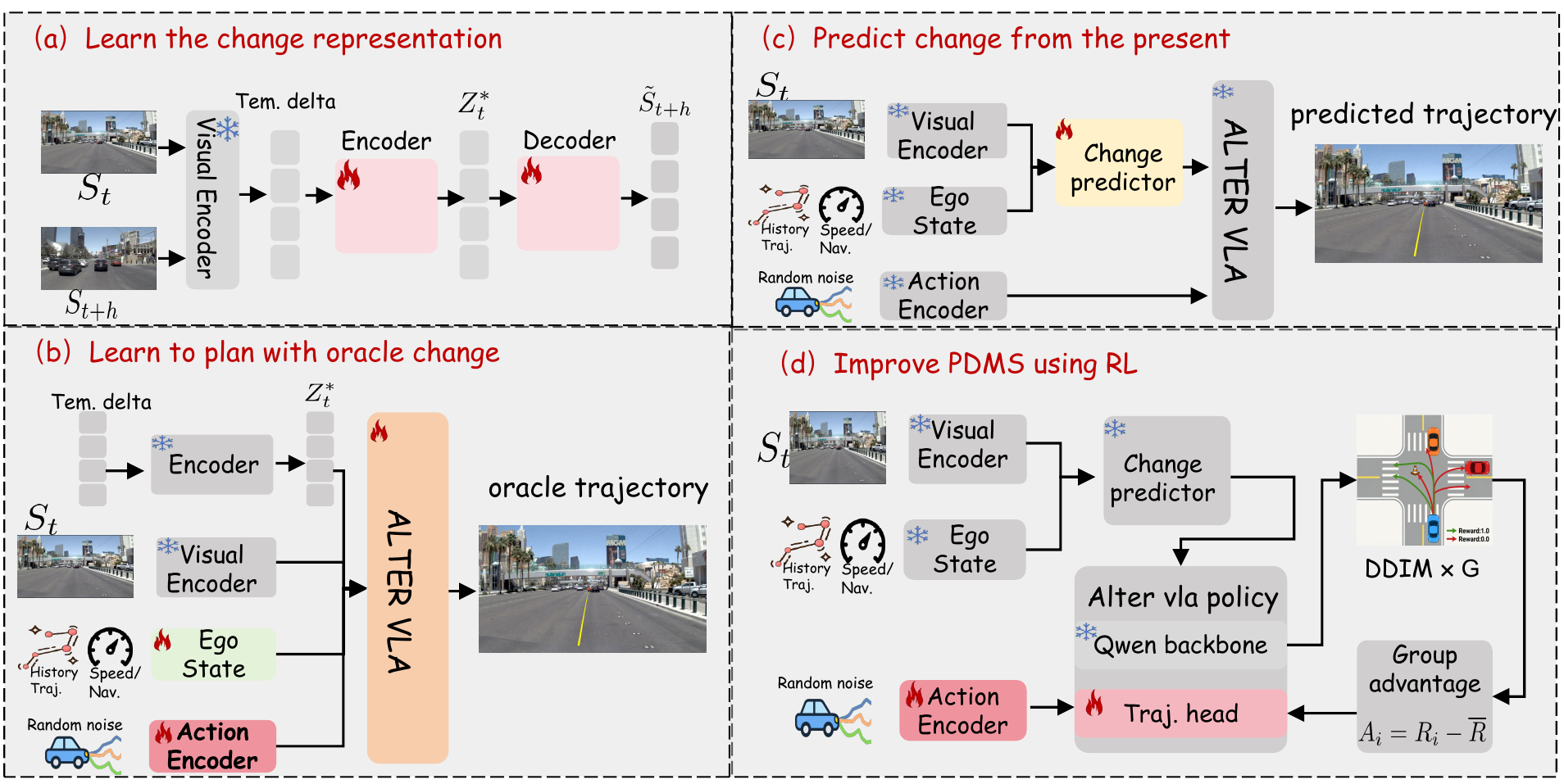}
    \caption{
    Four-stage training pipeline of AlterVLA.
    (a) Learn temporal change representations
    through future-feature reconstruction.
    (b) Train the planner with oracle change codes.
    (c) Train the predictor to supply compatible
    codes from current inputs while keeping
    the planner fixed.
    (d) Refine the trajectory head with
    Diffusion Dr.GRPO under predicted-change
    conditioning.
    The visual encoder remains frozen
    across all stages.
    }
    \label{fig:training_pipeline}
\end{figure}

\subsection{Horizon-Aware Change-Conditioned Planning}
\label{sec:change_planning}

Changes at different future horizons provide
distinct temporal context for the same
planning decision.
We preserve this distinction when transferring
change codes into the language backbone.
Each code is projected into the backbone
hidden space and augmented with a learned
horizon embedding $\mathbf{e}_h$:
\begin{equation}
\begin{aligned}
    \mathbf{T}_{t,h}
    &=
    \operatorname{LN}
    \left(
        \Pi(\widehat{\mathbf{Z}}_{t,h})
        +\mathbf{e}_h
    \right),
    \\
    \mathbf{P}_t
    &=
    \left[
        \mathbf{V}_t;
        \mathbf{C}_t;
        \{\mathbf{T}_{t,h}\}_{h\in\mathcal{H}}
    \right],
\end{aligned}
\label{eq:horizon_prefix}
\end{equation}
where $\Pi$ is a learned projection and
$[\cdot;\cdot]$ denotes token concatenation.
The prefix combines current scene context
with anticipated changes and their temporal
identities.

Building on shared-backbone action
modeling~\citep{huang2026mindvla},
the Qwen3.5-2B language backbone processes
this prefix together with noisy action tokens.
A lightweight trajectory head reads the
resulting action hidden states:
\begin{equation}
    \widehat{\mathbf{A}}_0
    =
    g_{\omega}
    \left(
        F_{\theta}
        \left(
            [\mathbf{P}_t;
             E_{\mathrm{act}}(\mathbf{A}_u,u)]
        \right)_{\mathrm{act}}
    \right),
    \label{eq:change_action}
\end{equation}
where $\mathbf{A}_u$ is a noisy normalized
trajectory at diffusion time $u$.
The head predicts its clean counterpart
$\widehat{\mathbf{A}}_0$.

The predicted-change prefix remains fixed
throughout sampling, making future-change
information available at every denoising step.
Temporal change therefore serves as a direct
condition for action generation in addition
to its role as a prediction target.
This conditioning takes place within the
shared backbone without a separate DiT planner.

Trajectory learning uses variance-preserving
diffusion with clean-trajectory prediction.
The action objective $\mathcal{L}_{\mathrm{act}}$
supervises normalized waypoints and denormalized
planar positions.
At inference, DPM-Solver++ iteratively updates
the trajectory using the clean estimates.
Normalization, diffusion, and sampling details
are provided in the appendix.

\subsection{Reinforcement Learning with Diffusion Dr.GRPO}
\label{sec:rl}

Reinforcement fine-tuning refines trajectory
generation under the predicted-change conditions
used at deployment.
For each scene, the frozen predictor supplies
a common prefix, and stochastic DDIM sampling
generates $G$ candidate trajectories.
Each candidate receives a PDMS-based reward
$r_i$ that accounts for driving safety,
compliance, progress, and comfort.

Diffusion Dr.GRPO centers rewards within each
group without dividing by their standard
deviation:
\begin{equation}
    a_i
    =
    r_i-\frac{1}{G}\sum_{j=1}^{G}r_j.
    \label{eq:group_advantage}
\end{equation}
The trajectory head is optimized with a
reward-weighted denoising likelihood surrogate
and a reference-policy regularizer:
\begin{equation}
    \mathcal{L}_{\mathrm{RL}}
    =
    -\mathbb{E}_{\mathrm{scene}}
    \left[
        \frac{1}{G}
        \sum_{i=1}^{G}
        \operatorname{sg}(a_i)\,
        \ell_{\omega,i}
    \right]
    +
    \beta\mathcal{L}_{\mathrm{BC}},
    \label{eq:rl_objective}
\end{equation}
where $\ell_{\omega,i}$ aggregates discounted
transition log-density surrogates over
stochastic denoising steps.
The reference term is computed from frozen
reference-policy rollouts and regularizes
changes to the pretrained behavior.

Only the trajectory head is updated.
The predictor and remaining model parameters
stay frozen, preserving the learned change
interface during policy refinement.
Reward composition, stochastic sampling,
and likelihood-surrogate details are provided
in Appendix~\ref{app:rl_details}.

\subsection{Four-Stage Training Pipeline}
\label{sec:training_pipeline}

The pipeline in Figure~\ref{fig:training_pipeline}
separates learning to represent temporal change,
learning to use it for planning, and learning
to predict it from current observations.
Oracle codes first establish the planner's
conditioning interface.
The predictor subsequently learns to supply
compatible codes while that interface remains
fixed.
This ordering allows the planner to learn
the use of future change before encountering
prediction errors.
The visual encoder remains frozen throughout.

\paragraph{Stage I: Establishing the Change Representation.}
The change encoder, reconstruction decoder,
and shared normalization are optimized with
$\mathcal{L}_{\mathrm{repr}}$.
Future-feature reconstruction supervises
compact codes of current-relative changes
at multiple horizons.
The representation modules are then frozen,
fixing the code space used by later stages.

\paragraph{Stage II: Learning to Plan with Oracle Change.}
Oracle codes from the frozen encoder replace
predicted codes in the prefix.
The language backbone and planning modules
are trained with $\mathcal{L}_{\mathrm{act}}$
to combine these codes with current visual
and ego context.
This stage establishes how temporal change
is used for action generation independently
of the accuracy of the change predictor.

\begin{table}[t]
    \centering
    \caption{
    Performance comparison on NAVSIM v1 navtest.
    Bold indicates the best performance under SFT
    and RFT settings.
    }
    \label{tab:navsim_v1}
    \small
    \setlength{\tabcolsep}{4pt}
    \renewcommand{\arraystretch}{1.08}
    \resizebox{\linewidth}{!}{%
    \begin{tabular}{
        @{}l|c|rrrrr|>{\columncolor{gray!20}}r@{}
    }
        \toprule
        \rowcolor{white}
        Method & Sensors
        & NC$\uparrow$
        & DAC$\uparrow$
        & TTC$\uparrow$
        & Comf.$\uparrow$
        & EP$\uparrow$
        & PDMS$\uparrow$ \\
        \midrule

        Constant Velocity & --
        & 68.0 & 57.8 & 50.0 & 100.0 & 19.4 & 20.60 \\

        Ego Status MLP & --
        & 93.0 & 77.3 & 83.6 & 100.0 & 62.8 & 65.60 \\

        \midrule

        Hydra-MDP-V$_{8192}$~\cite{li2024hydra}
        & $3\times$Cam+L
        & 97.9 & 91.7 & 92.9 & 100.0 & 77.6 & 83.00 \\

        UniAD~\cite{Hu_2023_CVPR}
        & $6\times$Cam
        & 97.8 & 91.9 & 92.9 & 100.0 & 78.8 & 83.40 \\

        LTF~\cite{chitta2022transfuser}
        & $3\times$Cam
        & 97.4 & 92.8 & 92.4 & 100.0 & 79.0 & 83.80 \\

        TransFuser~\cite{chitta2022transfuser}
        & $3\times$Cam+L
        & 97.7 & 92.8 & 92.8 & 100.0 & 79.2 & 84.00 \\

        PARA-Drive~\cite{weng2024drive}
        & $6\times$Cam
        & 97.9 & 92.4 & 93.0 & 99.8 & 79.3 & 84.00 \\

        Epona~\cite{zhang2025epona}
        & $3\times$Cam
        & 97.9 & 95.1 & 93.8 & 99.9 & 80.4 & 86.20 \\

        Hydra-MDP-V$_{8192}$-W-EP~\cite{li2024hydra}
        & $3\times$Cam+L
        & 98.3 & 96.0 & 94.6 & 100.0 & 78.7 & 86.50 \\

        ARTEMIS~\cite{feng2025artemis}
        & $3\times$Cam+L
        & 98.3 & 95.1 & 94.3 & 100.0 & 81.4 & 87.00 \\

        DiffusionDrive~\cite{liao2025diffusiondrive}
        & $3\times$Cam+L
        & 98.2 & 96.2 & 94.7 & 100.0 & 82.2 & 88.10 \\

        WoTE~\cite{li2025end}
        & $3\times$Cam+L
        & 98.5 & 96.8 & 94.9 & 99.9 & 81.9 & 88.30 \\

        \midrule
        \rowcolor{white}
        \multicolumn{8}{@{}l}{
            \textbf{VLMs-based Methods (SFT)}
        } \\

        AutoVLA-3B$^{\dagger}$~\cite{zhou2026autovla}
        & $3\times$Cam
        & 96.9 & 92.4 & 88.1 & 99.1 & 75.8 & 80.50 \\

        QwenVL3-4B$^{\star}$
        & $1\times$Cam
        & 96.0 & 91.0 & 90.8 & 99.7 & 76.3 & 80.80 \\

        ReCogDrive-2B~\cite{xiong2026recogdrive}
        & $3\times$Cam
        & 97.6 & 93.1 & 92.7 & \textbf{100.0}
        & 79.1 & 84.10 \\

        ReCogDrive-2B$^{\dagger}$~\cite{xiong2026recogdrive}
        & $3\times$Cam
        & 98.1 & 94.7 & 94.2 & \textbf{100.0}
        & 80.9 & 86.50 \\

        ReCogDrive-8B$^{\dagger}$~\cite{xiong2026recogdrive}
        & $3\times$Cam
        & 98.3 & 95.1 & 94.3 & \textbf{100.0}
        & 81.1 & 86.80 \\

        FLARE-4B~\cite{xie2026flare}
        & $1\times$Cam
        & 98.2 & 95.0 & 93.9 & \textbf{100.0}
        & 81.8 & 86.90 \\

        Qwen-Drive-1.0-SFT~\cite{zhou2026qwen}
        & --
        & 98.4 & \textbf{96.6} & 94.7 & \textbf{100.0}
        & \textbf{82.4} & 88.20 \\

        \midrule
        \rowcolor{gray!20}
        AlterVLA (ours)
        & $1\times$Cam
        & \textbf{99.7} & 96.1 & \textbf{97.5} & 95.7
        & 82.0 & \textbf{88.53} \\

        \midrule
        \rowcolor{white}
        \multicolumn{8}{@{}l}{
            \textbf{VLMs-based Methods (RFT)}
        } \\

        AutoVLA-3B~\cite{zhou2026autovla}
        & $3\times$Cam
        & 98.4 & 95.6 & \textbf{98.0} & 99.9
        & 81.9 & 89.10 \\

        DriveVLA-W0~\cite{ICLR2026_0d70423f}
        & $1\times$Cam
        & 98.7 & \textbf{99.1} & 95.3 & 99.3
        & 83.3 & 90.20 \\

        ReCogDrive-8B~\cite{xiong2026recogdrive}
        & $3\times$Cam
        & 97.8 & 97.7 & 94.9 & \textbf{100.0}
        & 86.3 & 90.50 \\

        ReCogDrive-2B~\cite{xiong2026recogdrive}
        & $3\times$Cam
        & 97.9 & 97.3 & 94.9 & \textbf{100.0}
        & 87.3 & 90.80 \\

        AutoVLA-3B$^{\ddagger}$~\citep{zhou2026autovla}
        & $3\times$Cam
        & 99.1 & 97.1 & 97.1 & \textbf{100.0}
        & 87.6 & 92.10 \\

        DriveVLA-W0$^{\ddagger}$~\cite{ICLR2026_0d70423f}
        & $3\times$Cam
        & 99.3 & 97.4 & 97.0 & 99.9
        & \textbf{88.3} & \textbf{93.00} \\

        FLARE-4B~\cite{xie2026flare}
        & $1\times$Cam
        & 98.5 & 98.4 & 96.0 & \textbf{100.0}
        & 86.0 & 91.40 \\

        Qwen-Drive-1.0-RL~\cite{zhou2026qwen}
        & --
        & 98.6 & 98.2 & 95.9 & \textbf{100.0}
        & 84.8 & 90.70 \\

        \midrule
        \rowcolor{gray!20}
        AlterVLA (ours)
        & $1\times$Cam
        & \textbf{99.7} & 98.3 & 97.8 & \textbf{100.0}
        & 84.9 & 90.94 \\

        \bottomrule
    \end{tabular}%
    }

    \vspace{3pt}
\end{table}

\paragraph{Stage III: Replacing Oracle Change with Predictions.}
The planner and representation modules remain
frozen, and the predictor is optimized with
$\mathcal{L}_{\mathrm{pred}}$.
Predicted codes occupy the same prefix positions
and use the same horizon embeddings as
oracle codes.
The learned planning interface can therefore
operate with current inputs, while latent
matching and reconstruction constrain the
predictions supplied to it.

\paragraph{Stage IV: Reinforcing Planning with Predicted Change.}
The trajectory head is refined with
$\mathcal{L}_{\mathrm{RL}}$ under predicted-change
conditioning, following Section~\ref{sec:rl}.
The predictor and remaining model parameters
stay frozen.
This final stage optimizes driving behavior
under the foresight conditions available
at deployment.

At inference, current observations and ego
information produce change tokens that
directly condition trajectory generation.
Future images, the oracle change encoder,
and the reconstruction decoder are unnecessary.

\begin{table}[t]
    \centering
    \caption{Reported performance on NAVSIM v2 navtest.}
    \label{tab:navsim_v2}
    \small
    \setlength{\tabcolsep}{3pt}
    \renewcommand{\arraystretch}{1.08}
    \resizebox{\linewidth}{!}{%
    \begin{tabular}{
        @{}l|rrrrrrrrr|>{\columncolor{gray!20}}r@{}
    }
        \toprule
        \rowcolor{white}
        Method
        & NC$\uparrow$
        & DAC$\uparrow$
        & EP$\uparrow$
        & TTC$\uparrow$
        & HC$\uparrow$
        & TLC$\uparrow$
        & DDC$\uparrow$
        & LK$\uparrow$
        & EC$\uparrow$
        & EPDMS$\uparrow$ \\
        \midrule

        TransFuser~\cite{chitta2022transfuser}
        & 97.7 & 92.8 & 79.2 & 92.8 & \textbf{100.0}
        & 99.9 & 98.3 & 67.6 & 95.3 & 77.8 \\

        Hydra-MDP~\cite{li2024hydra}
        & 97.5 & 96.3 & 80.1 & 93.0 & \textbf{100.0}
        & 99.9 & 98.3 & 65.5 & 97.4 & 79.8 \\

        Hydra-MDP++~\cite{li2025hydra}
        & 97.9 & 96.5 & 79.2 & 93.4 & \textbf{100.0}
        & \textbf{100.0} & 98.9 & 67.2 & 97.7 & 80.6 \\

        ARTEMIS~\cite{feng2025artemis}
        & 98.3 & 95.1 & 81.5 & 97.4 & \textbf{100.0}
        & 99.8 & 98.6 & 96.5 & \textbf{98.3} & 83.1 \\

        ReCogDrive-8B~\cite{xiong2026recogdrive}
        & 98.3 & 95.2 & 87.1 & 97.5 & 98.3
        & 99.8 & 99.5 & 96.6 & 86.5 & 83.6 \\

        DiffusionDrive~\cite{liao2025diffusiondrive}
        & 98.0 & 96.0 & 87.7 & 97.1 & 98.3
        & 99.8 & 99.5 & 97.2 & 87.6 & 84.3 \\

        VADv2~\cite{jiang2026vadv2}
        & 98.0 & 98.3 & 87.1 & 96.8 & 98.3
        & 99.8 & 99.4 & 95.2 & 88.1 & 85.8 \\

        DriveVLA-W0~\cite{ICLR2026_0d70423f}
        & 98.5 & \textbf{99.1} & 86.4 & 98.1 & 97.9
        & 99.7 & 98.0 & 93.2 & 58.9 & 86.1 \\

        AutoDrive-P$^3$ (Detailed)$^{\dagger}$%
        ~\cite{ye2026autodrive}
        & 99.1 & 97.4 & \textbf{88.0} & 98.7 & 98.3
        & 99.8 & 99.2 & 96.3 & 85.5 & 86.2 \\

        FLARE-4B~\cite{xie2026flare}
        & 98.8 & 96.6 & 87.9 & 98.2 & 98.4
        & 99.9 & 99.5 & 95.8 & 87.5 & 86.3 \\

        DriveWorld-VLA~\citep{liu2026driveworld}
        & 98.6 & \textbf{99.1} & 87.4 & 97.9 & 97.8
        & 99.8 & 99.6 & 97.0 & 78.6 & 86.8 \\

        \midrule
        \rowcolor{gray!20}
        AlterVLA (ours)
        & \textbf{99.7} & 96.1 & 86.0
        & \textbf{99.0} & 93.0
        & 99.9 & \textbf{99.7} & \textbf{98.3}
        & 78.45 & \textbf{87.8} \\

        \bottomrule
    \end{tabular}%
    }
    \vspace{3pt}
\end{table}

\section{Experiment}

\subsection{Experimental Setup}
\paragraph{Implementation Details.}
AlterVLA adopts Qwen3.5-2B with a frozen visual encoder.
Temporal change learning uses future supervision at
0.5, 1, 2, and 4 seconds.
Trajectory generation employs $x_0$ prediction with
DPM-Solver++, followed by Diffusion Dr.GRPO
fine-tuning using a PDMS-based reward.
Optimization details are provided in the appendix.

\paragraph{Dataset.}
Experiments use the NAVSIM benchmark~\citep{dauner2024navsim},
with navtrain for training and navtest for evaluation.
Given a current front-view image, ego history,
vehicle dynamics, and navigation command,
AlterVLA predicts eight waypoints over four seconds.
Future images are used only during training.

\paragraph{Evaluation Metrics.}
NAVSIM v1 ~\citep{dauner2024navsim} performance is measured by PDMS and
its component scores, with DDC additionally reported.
The evaluation weights for progress, TTC, and comfort
are 5, 5, and 2, respectively.
NAVSIM v2 ~\citep{pmlr-v305-cao25a} uses EPDMS with extended compliance
and comfort metrics.

\subsection{Main results}

On NAVSIM v1 (Table~\ref{tab:navsim_v1}), AlterVLA with Qwen3.5-2B and one front-view camera achieves \textbf{88.53 SFT PDMS}, 1.63 and 0.33 points above FLARE-4B and Qwen-Drive-1.0-SFT, respectively. It leads the listed SFT VLMs in PDMS, NC (99.7), and TTC (97.5). RFT raises PDMS to \textbf{90.94} (+2.41).

On Qwen3.5-4B, temporal-change conditioning also raises NAVSIM v1 SFT PDMS from 89.077 to 89.418 (Appendix~\ref{app:backbone_scale}).

After RFT on NAVSIM v1, AlterVLA leads the planner without temporal-change conditioning by \textbf{0.78 PDMS points} (Appendix Table~\ref{tab:rft_change_conditioning}).

On NAVSIM v2 (Table~\ref{tab:navsim_v2}), AlterVLA reaches \textbf{87.82 EPDMS}, with gains of 1.02 and 1.52 points over the reported DriveWorld-VLA and FLARE-4B results. NC, TTC, and lane keeping reach 99.68, 99.01, and 98.30. Drivable-area compliance and extended comfort leave room for improvement. Cross-paper comparisons may differ in human penalty filtering.

\paragraph{Effect of Future Representations and Temporal Horizons.}
Table~\ref{tab:temporal_ablation} examines the contribution
of future conditioning, the choice of future representation,
and the coverage of prediction horizons.
These comparisons assess whether the benefit comes
from introducing future information alone or also
from how that information is represented and organized.
Full-state prediction achieves 88.20 PDMS,
compared with 86.27 without temporal change,
showing the benefit of future conditioning.
Multi-horizon change prediction further increases
PDMS to 88.53, with higher NC (99.68 vs.\ 99.20)
and DAC (96.12 vs.\ 95.45), while matching EP,
TTC, and comfort at the reported precision.
This result favors temporal-change conditioning
over full-state prediction in the evaluated configurations.
Single-horizon change prediction at 1 and 2 seconds
achieves 87.20 and 87.63 PDMS, respectively.
Both single-horizon models use 128 tokens at their respective horizons. With the same total budget, allocating 32 tokens to each of four horizons improves PDMS from 87.63 for the 2-second baseline to \textbf{88.53}.
Overall, predicted multi-horizon changes improve PDMS
by 2.26 points over the no-change baseline.
The oracle variant further evaluates performance
when change tokens are extracted from ground-truth
future observations.
It reaches 89.10 PDMS, leaving a 0.57-point gap
to predicted conditioning.
This comparison shows that the deployable predictor
approaches the oracle reference without requiring
future observations at inference.

\begin{figure}[t]
    \centering
    \includegraphics[width=\linewidth]{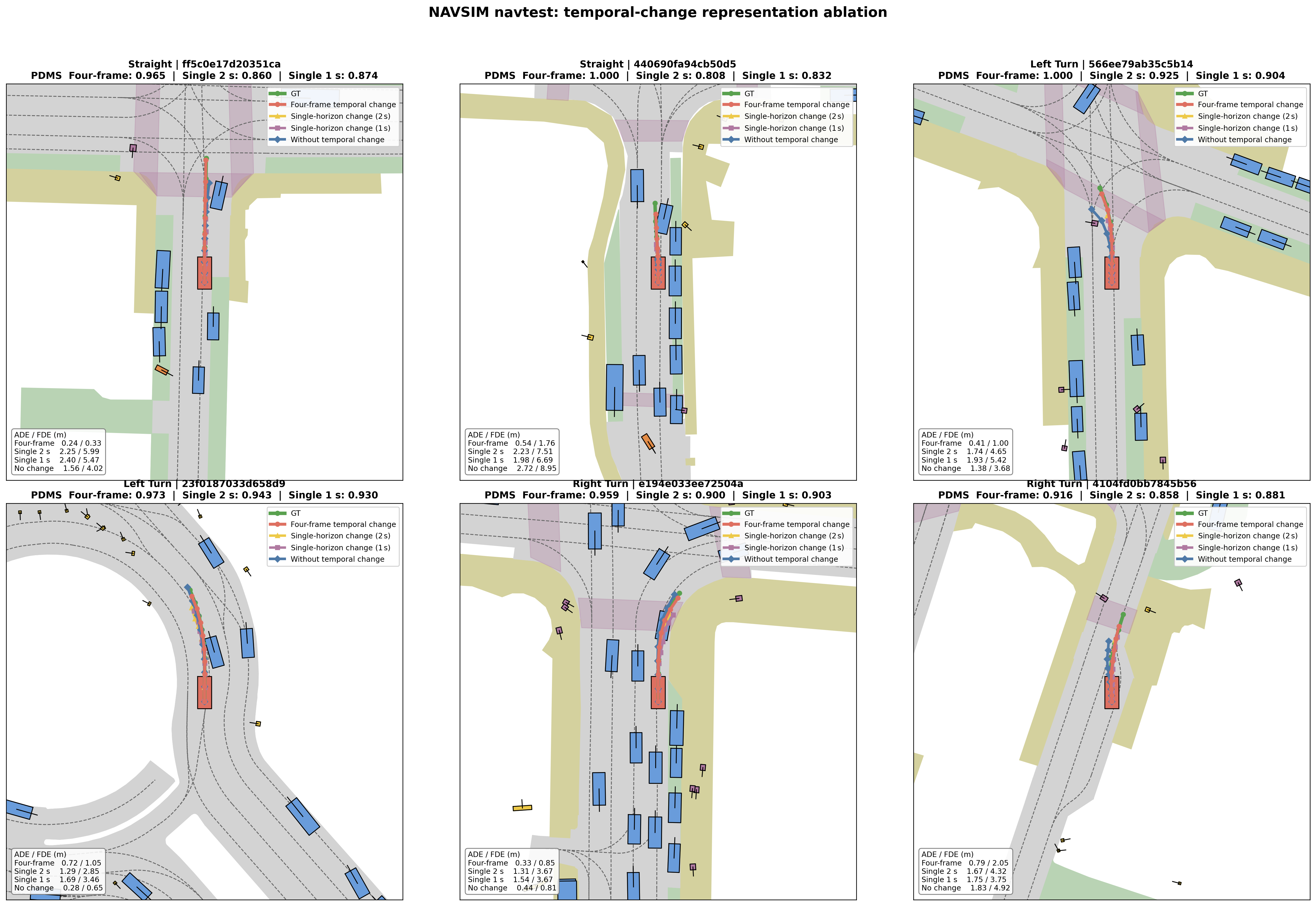}
    \caption{
Qualitative comparison on NAVSIM navtest across
straight-driving, left-turn, and right-turn scenarios.
Green denotes GT; red, yellow, purple, and blue
represent four-frame temporal change, single-horizon
change at 2\,s and 1\,s, and planning without temporal
change, respectively.
    }
    \label{fig:trajectory_comparison}
\end{figure}

\paragraph{Qualitative Analysis of Temporal Change.}
In Figure~\ref{fig:trajectory_comparison}, multi-horizon conditioning lowers ADE and FDE relative to both single-horizon variants in all six examples. Relative to the no-change baseline it lowers ADE in five of six cases, with mixed endpoint gains. In the top-middle scene, ADE/FDE fall from 2.72/8.95\,m to \textbf{0.54/1.76\,m}.
\begin{table}[t]
    \centering
    \caption{
    Ablation of future representations and temporal horizons.
    Bold indicates the best result among deployable variants.
    The oracle reference uses ground-truth future observations.
    }
    \label{tab:temporal_ablation}
    \small
    \setlength{\tabcolsep}{4pt}
    \renewcommand{\arraystretch}{1.08}
    \begin{tabularx}{\linewidth}{
    @{}>{\raggedright\arraybackslash}Xrrrrrr@{}
}
        \toprule
        Variant
        & NC$\uparrow$
        & DAC$\uparrow$
        & EP$\uparrow$
        & TTC$\uparrow$
        & Comf.$\uparrow$
        & PDMS$\uparrow$ \\
        \midrule

        Without temporal change
        & 98.90 & 95.80 & 80.60
        & 94.10 & 95.20 & 86.27 \\

        Multi-horizon full-state prediction
        & 99.20 & 95.45 & \textbf{82.03}
        & \textbf{97.51} & \textbf{95.74} & 88.20 \\

        Single-horizon change (1\,s)
        & 99.40 & 96.10 & 81.30
        & 95.40 & 95.10 & 87.20 \\

        Single-horizon change (2\,s)
        & 99.30 & 96.10 & 81.20
        & 96.70 & 95.30 & 87.63 \\

        \rowcolor{gray!20}
        Multi-horizon change (predicted)
        & \textbf{99.68} & \textbf{96.12}
        & \textbf{82.03} & \textbf{97.51}
        & \textbf{95.74} & \textbf{88.53} \\

        \midrule
        \multicolumn{7}{@{}l}{
            \textit{Oracle reference}
        } \\

        Multi-horizon change (oracle)
        & 99.71 & 96.55 & 82.70
        & 97.72 & 96.05 & 89.10 \\

        \bottomrule
\end{tabularx}
\end{table}

With 128 tokens per scene in both variants, temporal-change prediction improves over full-state prediction by \textbf{0.33}, \textbf{0.47}, and \textbf{0.41} PDMS points across three paired training seeds (mean \textbf{0.40}, sample SD 0.07) and by \textbf{0.33--0.50} points across 1--10 denoising steps (Appendix~\ref{app:seed_step_ablation}).

\paragraph{Effect of Trajectory Generation Methods.}
Table~\ref{tab:sampler_ablation} compares complete generation configurations. DPM-Solver++ achieves \textbf{88.53 PDMS} versus 88.19 for DDIM and 87.97 for flow matching. Relative to DDIM it improves TTC and comfort by 0.51 and 1.24 points, while DDIM leads DAC by 0.28 points.

\begin{table}[t]
    \centering
    \caption{
    Ablation of trajectory generation methods.
    }
    \label{tab:sampler_ablation}
    \small
    \setlength{\tabcolsep}{6pt}
    \renewcommand{\arraystretch}{1.08}
    \begin{tabularx}{\linewidth}{@{}>{\raggedright\arraybackslash}Xrrrrrr@{}}
        \toprule
        Method
        & NC$\uparrow$
        & DAC$\uparrow$
        & EP$\uparrow$
        & TTC$\uparrow$
        & Comf.$\uparrow$
        & PDMS$\uparrow$ \\
        \midrule

        DDIM
        & 99.50 & \textbf{96.40} & 81.87
        & 97.00 & 94.50 & 88.19 \\

        Flow Matching
        & 99.40 & 96.20 & 81.69
        & 96.90 & 94.60 & 87.97 \\

        \rowcolor{gray!20}
        DPM-Solver++
        & \textbf{99.68} & 96.12 & \textbf{82.03}
        & \textbf{97.51} & \textbf{95.74}
        & \textbf{88.53} \\

        \bottomrule
    \end{tabularx}
\end{table}

\paragraph{Effect of Training Schedule.}
Both the oracle-first and direct-training variants use predicted change
tokens from the same frozen predictor at inference. Compared with direct
training, oracle-first training improves NAVSIM v1 PDMS by
\textbf{4.93 points after SFT} and \textbf{3.40 points after RFT}
(Table~\ref{tab:training_schedule}). Joint fine-tuning improves SFT PDMS
from 88.53 to \textbf{89.10}, while initializing RFT from the original
Stage~III checkpoint yields a \textbf{0.87-point} higher final PDMS
(90.94 vs.\ 90.07).

\begin{table}[t]
    \centering
    \caption{Effect of the training schedule on NAVSIM v1 PDMS.}
    \label{tab:training_schedule}
    \small
    \setlength{\tabcolsep}{8pt}
    \renewcommand{\arraystretch}{1.08}
    \begin{tabular}{@{}lrr@{}}
        \toprule
        Configuration & SFT PDMS$\uparrow$ & RFT PDMS$\uparrow$ \\
        \midrule
        Direct training with predicted change tokens & 83.60 & 87.54 \\
        Original Stage III (oracle-first) & 88.53 & \textbf{90.94} \\
        Joint fine-tuning after Stage III & \textbf{89.10} & 90.07 \\
        \bottomrule
    \end{tabular}
\end{table}

\paragraph{Inference Efficiency.}
The shared-backbone implementation reduces measured latency and GPU memory use relative to the standalone DiT (Table~\ref{tab:planner_efficiency}). Timing includes input preprocessing, visual encoding, change prediction, all denoising steps, and trajectory postprocessing.

\begin{table}[t]
    \centering
    \caption{End-to-end inference on 8 NVIDIA H20 GPUs with a batch size of 16 per GPU. Throughput assumes the reported latency is for a full batch of 128 samples.}
    \label{tab:planner_efficiency}
    \small
    \setlength{\tabcolsep}{6pt}
    \renewcommand{\arraystretch}{1.08}
    \begin{tabular}{@{}lrrr@{}}
        \toprule
        Planner & Latency (ms)$\downarrow$ & VRAM (MB)$\downarrow$ & Throughput (samples/s)$\uparrow$ \\
        \midrule
        Standalone DiT & 87 & 3,971 & 1,471 \\
        AlterVLA (shared backbone) & \textbf{64} & \textbf{2,478} & \textbf{2,000} \\
        \bottomrule
    \end{tabular}
\end{table}

\section{Conclusion}
\label{sec:conclusion}

AlterVLA integrates visual foresight with continuous
trajectory generation using temporal change tokens
learned in the feature space of a frozen VLM visual encoder.
Predicted multi-horizon changes enter the shared backbone
prefix and condition action denoising through a lightweight
trajectory head, without a separate DiT planner.
Experiments on NAVSIM demonstrate strong supervised
planning performance, while ablations support temporal-change
conditioning and its extension across multiple future horizons.

A remaining limitation is that the temporal change
predictor is deterministic.
Although change conditioning improves supervised trajectory
generation, all RL rollouts for a given scene receive
the same predicted change tokens.
This shared condition may bias sampling toward a limited
set of behaviors and reduce exploration, despite stochastic
action denoising.
Whether this effect constrains RL gains requires
further investigation.
Future work will measure trajectory diversity and explore
stochastic or multimodal change prediction, together with
diversity-aware rollout strategies, to improve exploration
and the effectiveness of reinforcement fine-tuning.

\section*{AI Use Statement}

Generative AI tools were used to assist with language
polishing, including grammar, clarity, and readability.
The authors reviewed the AI-assisted revisions and
take full responsibility for the accuracy and integrity
of the final manuscript.

\section*{Ethics Statement}

AlterVLA is evaluated on NAVSIM using recorded driving
scenes and simulation-based metrics.
These benchmark results do not establish safety
for deployment on public roads.
Real-world deployment requires further validation
under diverse traffic conditions and appropriate
safety safeguards.
Responsible use of the data and model requires
adherence to the source data licenses and protection
of privacy in driving-scene imagery.

\section*{Reproducibility Statement}

The architecture and training objectives are described
in Section~\ref{sec:methodology}.
Appendix~\ref{app:method_details} provides additional
details on temporal change modeling, trajectory
generation, and reinforcement fine-tuning.
Model configurations, four-stage training
hyperparameters, and sampling settings are documented
in Tables~\ref{tab:architecture_config},
\ref{tab:four_stage_config}, and
\ref{tab:sampling_rl_config}, respectively,
to support reproduction of the reported experiments.

\clearpage

\bibliography{iclr2027_conference}
\bibliographystyle{iclr2027_conference}

\clearpage

\appendix
\section{Appendix}
\subsection{Motivation and Qualitative Analysis}
\label{app:motivation}

\paragraph{Why predict temporal changes?}
Current observations already provide the planner with
scene appearance and spatial context.
Future representations contain both this shared content
and information about how the scene evolves.
AlterVLA therefore represents future evolution relative
to the current observation:
\begin{equation}
    \Delta_{t,h}
    =
    \mathcal{N}(\mathbf{S}_{t+h})
    -
    \mathcal{N}(\mathbf{S}_{t}),
    \qquad h\in\mathcal{H},
\end{equation}
where $\mathcal{N}$ denotes a shared feature normalization
and $\mathcal{H}=\{0.5,1,2,4\}$ seconds.
All horizons use the same current reference.
The resulting change tokens complement the current
visual prefix with information about future evolution.

This formulation introduces a representation bias rather
than additional information: given the current features,
an uncompressed feature difference and the corresponding
future features determine each other.
The motivation is to allocate a limited latent
representation explicitly to temporal variation.
Such variation can reflect ego motion, changing viewpoints,
and the evolution of surrounding traffic; it should not
be interpreted as isolated object motion.
Multiple horizons provide supervision over both
near-term and longer-term scene evolution.

\begin{figure}[htbp]
    \centering
    \includegraphics[width=\linewidth]
    {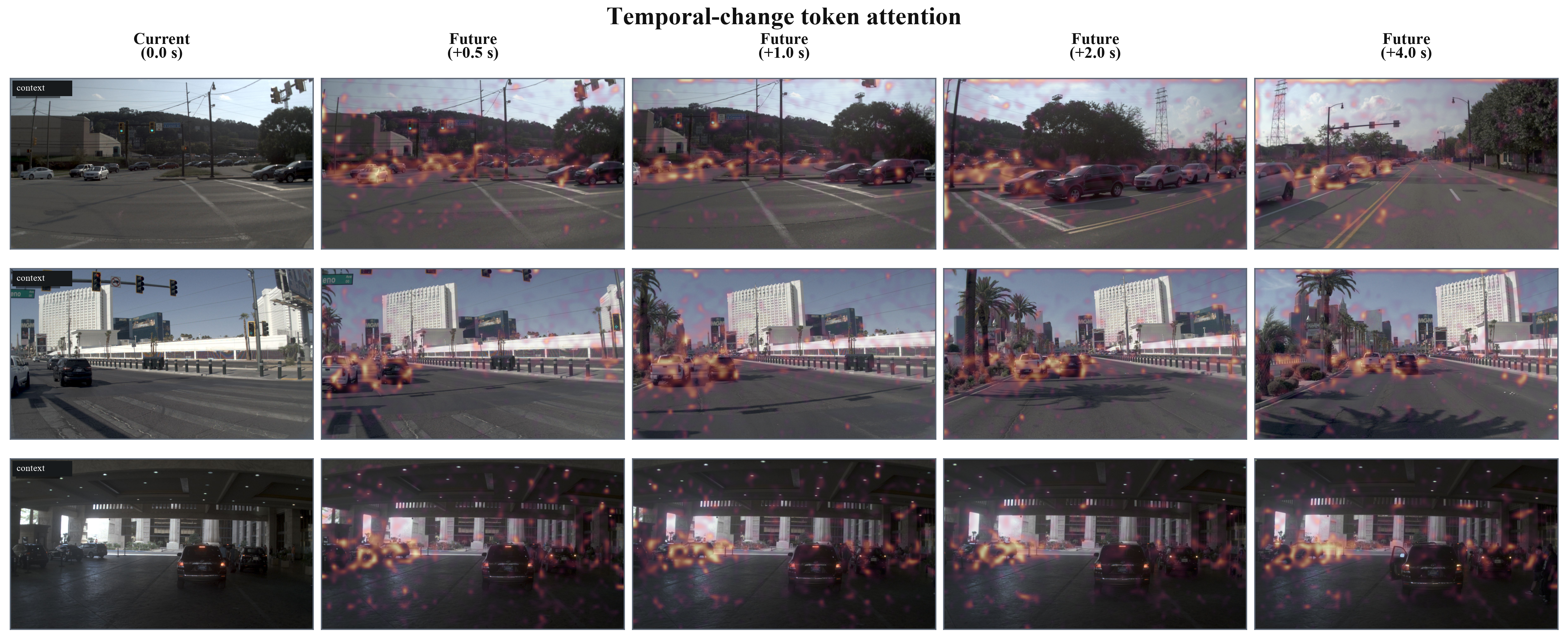}
    \caption{
\textbf{Attention of temporal-change tokens.}
Each row shows the current observation and future
views at four horizons.
Heatmaps aggregate attention from change tokens
to visual patches, averaged over the last four
layers of the change encoder, eight attention heads,
and 32 change tokens.
These visualizations analyze the oracle change
encoder using current and future observations.
Future observations are not required by the
deployed predictor or planner.
}
    \label{fig:temporal_attention}
\end{figure}

\paragraph{Qualitative evidence.}
Figure~\ref{fig:temporal_attention} visualizes attention
from change tokens to visual patches in turning and
low-light scenes.
Attention is distributed over road structure,
surrounding vehicles, and other scene regions whose
appearance evolves over time.
These observations illustrate the visual information
aggregated by the change representation.
They do not establish a causal explanation of planning
decisions or demonstrate superiority over full-state
prediction.
The planning ablation in
Table~\ref{tab:temporal_ablation}
provides complementary evidence for the benefit of
change conditioning in the evaluated configurations.

\subsection{Additional Method Details}
\label{app:method_details}

\paragraph{Change encoder and reconstruction decoder.}
The frozen visual encoder extracts current and future
visual features.
After shared normalization, their differences are
projected to the representation width and concatenated
with learned query tokens.
A Transformer encoder processes this sequence,
and the query outputs are projected to compact
change tokens.

During representation learning, a reconstruction decoder
combines the change tokens with current visual features
to reconstruct the corresponding future features:
\begin{equation}
    \widehat{\mathbf{S}}_{t+h}
    =
    D_{\psi}
    \bigl(
        \mathbf{S}_{t},
        E_{\phi}(\Delta_{t,h})
    \bigr).
\end{equation}
The decoder projects normalized current features and
change tokens into a shared space, processes their
concatenation with Transformer blocks, and reads
reconstructed features from the visual-token positions.
Its targets are the original future visual features.
The representation loss is
\begin{equation}
    \mathcal{L}_{\mathrm{repr}}
    =
    \frac{1}{|\mathcal{H}|}
    \sum_{h\in\mathcal{H}}
    \left[
        \operatorname{MAE}
        (\widehat{\mathbf{S}}_{t+h},\mathbf{S}_{t+h})
        +
        \operatorname{MSE}
        (\widehat{\mathbf{S}}_{t+h},\mathbf{S}_{t+h})
    \right],
\end{equation}
where both errors are averaged over feature elements.
Reconstruction encourages the compressed tokens to
retain information about future evolution.
The decoder supplies training supervision and is
not used during trajectory generation.

\paragraph{Change prediction.}
The predictor uses horizon-specific learned queries
to estimate change tokens from current inputs.
Its memory contains current visual features,
compressed visual tokens, and ego-context tokens,
with separate projections and token-type embeddings.
Each predictor block contains query self-attention,
cross-attention to this memory, and a feed-forward
network.
Queries for all horizons are processed together,
allowing information exchange across horizons.

The predictor is supervised by frozen oracle change
tokens and future-feature reconstruction through the
frozen decoder:
\begin{equation}
\begin{aligned}
    \mathcal{L}_{\mathrm{pred}}
    ={}&
    \operatorname{SmoothL1}
    \left(
        \widehat{\mathbf{Z}}_{t},
        \operatorname{sg}(\mathbf{Z}^{*}_{t})
    \right) \\
    &+
    \frac{1}{|\mathcal{H}|}
    \sum_{h\in\mathcal{H}}
    \operatorname{MAE}
    \left(
        D_{\psi}(\mathbf{S}_{t},
                 \widehat{\mathbf{Z}}_{t,h}),
        \mathbf{S}_{t+h}
    \right).
\end{aligned}
\end{equation}
Although the decoder parameters remain frozen,
the reconstruction loss propagates gradients to the
predictor through its predicted tokens.
No trajectory loss is used in this stage.

\paragraph{Planning prefix and action tokens.}
Current visual features are compressed to 256 tokens.
Two additional tokens encode ego history and vehicle
dynamics with the navigation command.
The predictor produces 32 change tokens per horizon,
giving 128 change tokens in total.
After projection to the backbone width and addition
of horizon embeddings, these tokens form a
386-token planning prefix:
\begin{equation}
    \mathbf{P}_{t}
    =
    \left[
        \mathbf{V}_{t};
        \mathbf{C}_{t};
        \mathbf{T}_{t,0.5};
        \mathbf{T}_{t,1};
        \mathbf{T}_{t,2};
        \mathbf{T}_{t,4}
    \right].
\end{equation}
Eight noisy action tokens are appended to this prefix.
Each action token combines an embedded noisy waypoint
with a diffusion-time embedding.
The shared backbone processes the resulting sequence,
and a lightweight multilayer perceptron maps action
hidden states to clean trajectory estimates.

\paragraph{Trajectory normalization and supervision.}
Each trajectory contains eight ego-frame waypoints
$(x,y,\theta)$ spanning four seconds.
For each coordinate, the first and 99th percentiles
of the training trajectories define normalization
bounds $\mathbf{l}$ and $\mathbf{u}$:
\begin{equation}
    \mathbf{A}_{0}
    =
    2\frac{\mathbf{A}-\mathbf{l}}
            {\mathbf{u}-\mathbf{l}}
    -1,
\end{equation}
with elementwise operations.
Predicted normalized coordinates are clipped to
$[-1,1]$ when converted back to physical coordinates.

Training corrupts the normalized trajectory using
a variance-preserving diffusion process,
$\mathbf{A}_{s}
=\alpha(s)\mathbf{A}_{0}+\sigma(s)\boldsymbol{\epsilon}$,
where $\boldsymbol{\epsilon}\sim\mathcal{N}(0,\mathbf{I})$
and $s$ is sampled uniformly from
$[10^{-3},1]$.
The planning objective combines normalized trajectory
regression with a position loss in physical coordinates:
\begin{equation}
\begin{aligned}
    \mathcal{L}_{\mathrm{act}}
    ={}&
    \frac{1}{8}\sum_{j=1}^{8}
    \left\|
        \widehat{\mathbf{A}}_{0,j}
        -
        \mathbf{A}_{0,j}
    \right\|_{2}^{2} \\
    &+
    0.1\,
    \operatorname{SmoothL1}
    \left(
        \widehat{\mathbf{A}}^{xy},
        \mathbf{A}^{xy}
    \right).
\end{aligned}
\end{equation}
DPM-Solver++ is used for trajectory sampling at inference.

\paragraph{Reinforcement-learning implementation.}
\label{app:rl_details}
Reinforcement fine-tuning updates only the trajectory
head; the remaining modules are frozen, and no LoRA
adapters are used.
For each scene, stochastic DDIM sampling generates
a group of $G$ candidate trajectories.
Their rewards are computed as
\begin{equation}
    r_i
    =
    \mathrm{NC}_i
    \mathrm{DAC}_i
    \mathrm{DDC}_i
    \frac{
        w_{\mathrm{EP}}\mathrm{EP}_i
        +
        w_{\mathrm{TTC}}\mathrm{TTC}_i
        +
        w_{\mathrm{C}}\mathrm{C}_i
    }{
        w_{\mathrm{EP}}+
        w_{\mathrm{TTC}}+
        w_{\mathrm{C}}
    }.
\end{equation}
All reward components are evaluated on the
$[0,1]$ scale.
Training uses weights $(10,5,2)$ for progress,
time-to-collision, and comfort, whereas reported
NAVSIM v1 evaluation uses $(5,5,2)$.

The group advantage subtracts the mean reward without
dividing by the group standard deviation.
For stochastic denoising transition $k$, the
optimization surrogate averages clipped Gaussian
log densities over the 24 trajectory coordinates:
\begin{equation}
    \ell_{i,k}
    =
    \frac{1}{24}
    \sum_{d=1}^{24}
    \operatorname{clip}
    \left(
        \log p_{\omega}
        (a_{i,k+1,d}\mid\mathbf{A}_{i,k},\mathbf{P}_{t}),
        -5,2
    \right).
\end{equation}
The final deterministic transition is excluded.
The resulting objective is
\begin{equation}
    \mathcal{L}_{\mathrm{RL}}
    =
    -\mathbb{E}
    \left[
        \frac{1}{G K_s}
        \sum_{i=1}^{G}
        \sum_{k=0}^{K_s-1}
        \operatorname{sg}(a_i)
        \gamma^{K_s-1-k}
        \ell_{i,k}
    \right]
    +
    \beta\mathcal{L}_{\mathrm{BC}},
\end{equation}
where $K_s$ is the number of stochastic transitions.
The reference loss $\mathcal{L}_{\mathrm{BC}}$
is the negative mean transition log-density surrogate
on chains sampled from a frozen pre-RL policy,
without the denoising discount.
It regularizes the updated policy toward its
supervised initialization.
Each fresh rollout batch is used for one optimization
update, without a PPO likelihood ratio or ratio clipping.

\subsection{Four-Stage Training Configuration}
\label{app:training_configuration}

Training separates representation learning, planning,
change prediction, and reward-based refinement.
The visual encoder remains frozen throughout.
Stage I trains the change encoder and reconstruction
decoder.
Stage II trains the language backbone and planning
modules using frozen oracle change tokens.
Stage III trains only the change predictor while
keeping the representation model and planner frozen.
Stage IV uses predicted changes and updates only
the trajectory head.

Tables~\ref{tab:architecture_config}--%
\ref{tab:sampling_rl_config}
summarize the architecture, optimization, and
sampling settings.
Batch sizes count scenes before group sampling.
Gradient accumulation is adjusted to obtain the
specified global scene batch size.

\begin{table}[htbp]
    \centering
    \caption{Architecture configuration of AlterVLA.}
    \label{tab:architecture_config}
    \small
    \setlength{\tabcolsep}{6pt}
    \renewcommand{\arraystretch}{1.08}
    \begin{tabular}{@{}lr@{}}
        \toprule
        Configuration & Value \\
        \midrule
        Backbone & Qwen3.5-2B \\
        Input cameras & One front-view camera \\
        Future horizons (s) & $\{0.5,1,2,4\}$ \\
        Queries per horizon & 32 \\
        Total change tokens & 128 \\
        Change latent dimension & 256 \\
        Encoder / decoder / predictor layers & 12 / 12 / 12 \\
        Representation hidden width & 512 \\
        Attention heads & 8 \\
        Feed-forward width & 2048 \\
        Visual prefix tokens & 256 \\
        Ego-context tokens & 2 \\
        Total prefix tokens & 386 \\
        Action tokens & 8 \\
        Trajectory duration & 4\,s \\
        Trajectory-head widths & $512 \rightarrow 256 \rightarrow 3$ \\
        \bottomrule
    \end{tabular}
\end{table}


\begin{table}[htbp]
    \centering
    \caption{
    Four-stage optimization settings from the
    provided training configurations.
    Global batch size counts scenes.
    }
    \label{tab:four_stage_config}
    \small
    \setlength{\tabcolsep}{4pt}
    \renewcommand{\arraystretch}{1.12}
    \resizebox{\linewidth}{!}{%
    \begin{tabular}{@{}lcccc@{}}
        \toprule
        Setting
        & Stage I
        & Stage II
        & Stage III
        & Stage IV \\
        \midrule

        Objective
        & Representation
        & Oracle planning
        & Change prediction
        & RL refinement \\

        Trainable modules
        & \shortstack{Change encoder\\and decoder}
        & \shortstack{Language backbone\\and planning modules}
        & \shortstack{Change\\predictor}
        & \shortstack{Trajectory\\head} \\

        Optimizer
        & AdamW & AdamW & AdamW & AdamW \\

        Peak learning rate
        & $10^{-4}$
        & $2\times10^{-5}$
        & $2\times10^{-5}$
        & $10^{-6}$ \\

        Global scene batch size
        & 16 & 16 & 16 & 8 \\

        Per-device micro-batch size
        & 1 & 1 & 1 & 1 \\

        Maximum optimization steps
        & 20{,}000 & 20{,}000 & 20{,}000 & 2{,}000 \\

        Warmup ratio
        & 0.05 & 0.05 & 0.05 & 0 \\

        Learning-rate schedule
        & Cosine & Cosine & Cosine & Constant \\

        Weight decay
        & 0 & $10^{-5}$ & $10^{-5}$ & 0 \\

        Gradient clipping norm
        & 1.0 & 1.0 & 1.0 & 1.0 \\

        Precision
        & BF16 & BF16 & BF16 & BF16 \\

        Random seed
        & 42 & 42 & 42 & 42 \\

        Reconstruction MAE / MSE weights
        & $1 / 1$ & -- & -- & -- \\

        Position-loss weight
        & -- & 0.1 & -- & -- \\

        Latent / reconstruction loss weights
        & -- & -- & $1 / 1$ & -- \\

        Trajectory-loss weight in predictor training
        & -- & -- & 0 & -- \\

        Reference-policy loss weight
        & -- & -- & -- & 0.1 \\

        LoRA
        & No & No & No & No \\

        \bottomrule
    \end{tabular}%
    }
\end{table}


\begin{table}[htbp]
    \centering
    \caption{
    Trajectory diffusion and reinforcement-learning
    sampling settings.
    }
    \label{tab:sampling_rl_config}
    \small
    \setlength{\tabcolsep}{6pt}
    \renewcommand{\arraystretch}{1.08}
    \begin{tabular}{@{}lr@{}}
        \toprule
        Setting & Value \\
        \midrule
        \multicolumn{2}{@{}l}{
            \textit{Supervised trajectory generation}
        } \\
        Normalization percentiles & 1st / 99th \\
        Diffusion process & Linear VP \\
        Minimum / maximum diffusion rate & $0.1 / 20$ \\
        Minimum diffusion time & $10^{-3}$ \\
        Inference sampler & DPM-Solver++ \\
        Inference denoising steps & 10 \\
        Inference initial-noise scale & 0.5 \\

        \midrule
        \multicolumn{2}{@{}l}{
            \textit{Reinforcement fine-tuning}
        } \\
        Rollout sampler & Stochastic DDIM \\
        Candidates per scene $G$ & 8 \\
        Total denoising transitions $K$ & 5 \\
        Optimized stochastic transitions $K_s$ & 4 \\
        DDIM stochasticity $\eta$ & 1.0 \\
        Rollout initial-noise scale & 1.0 \\
        Minimum transition standard deviation & 0.04 \\
        Clean-trajectory clipping range & $[-1,1]$ \\
        Transition-noise clipping range & $[-5,5]$ \\
        Per-coordinate log-density clipping & $[-5,2]$ \\
        Denoising discount $\gamma$ & 0.6 \\
        Reference-policy coefficient $\beta$ & 0.1 \\
        Updates per rollout batch & 1 \\
        Training reward weights (EP / TTC / C)
        & $10 / 5 / 2$ \\
        Evaluation weights (EP / TTC / C)
        & $5 / 5 / 2$ \\
        \bottomrule
    \end{tabular}
\end{table}

\subsection{Effect of Backbone Scale}
\label{app:backbone_scale}

To test whether temporal-change conditioning remains useful with a larger VLM, we evaluate AlterVLA and a variant without temporal-change conditioning using Qwen3.5-4B. Table~\ref{tab:backbone_scale} reports NAVSIM v1 PDMS after supervised fine-tuning. Temporal-change conditioning improves PDMS by \textbf{0.341 points} at the 4B scale. This comparison tests scaling within the Qwen3.5 family. Evaluating other VLM families remains future work.

\begin{table}[H]
    \centering
    \caption{Temporal-change conditioning with Qwen3.5-4B on NAVSIM v1.}
    \label{tab:backbone_scale}
    \small
    \setlength{\tabcolsep}{8pt}
    \renewcommand{\arraystretch}{1.08}
    \begin{tabular}{@{}lr@{}}
        \toprule
        Configuration & SFT PDMS$\uparrow$ \\
        \midrule
        Without temporal-change conditioning & 89.077 \\
        AlterVLA with temporal-change conditioning & \textbf{89.418} \\
        \bottomrule
    \end{tabular}
\end{table}

\subsection{Reinforcement Fine-Tuning with and without Temporal-Change Conditioning}
\label{app:rft_change_conditioning}

\begin{table}[H]
    \centering
    \caption{NAVSIM v1 PDMS before and after applying the same RFT procedure to both planners. The gain is RFT PDMS minus SFT PDMS.}
    \label{tab:rft_change_conditioning}
    \small
    \setlength{\tabcolsep}{8pt}
    \renewcommand{\arraystretch}{1.08}
    \begin{tabular}{@{}lrrr@{}}
        \toprule
        Configuration & SFT PDMS$\uparrow$ & RFT PDMS$\uparrow$ & RFT gain \\
        \midrule
        Without temporal-change conditioning & 86.27 & 90.16 & $+3.89$ \\
        AlterVLA with predicted temporal changes & \textbf{88.53} & \textbf{90.94} & $+2.41$ \\
        \bottomrule
    \end{tabular}
\end{table}

\clearpage
\subsection{Reproducibility Across Training Seeds and Denoising Steps}
\label{app:seed_step_ablation}

To evaluate the stability of temporal-change conditioning relative to full-state prediction under a matched budget, both variants use 128 foresight tokens per scene (32 tokens at each of 0.5, 1, 2, and 4\,s) with matched planner capacity, training stages, and optimization settings. All scores report NAVSIM v1 SFT PDMS.

Table~\ref{tab:paired_seeds} reports three paired training seeds. Temporal-change prediction outperforms full-state prediction on every seed, with a mean gain of \textbf{0.40 PDMS points} (sample SD 0.07, $n=3$). Table~\ref{tab:denoising_steps} further sweeps the number of inference denoising steps from 1 to 10 on the seed-42 models, showing consistent gains ranging from \textbf{0.33 to 0.50 PDMS points}.

\begin{table}[H]
    \centering
    \caption{Paired training seeds comparing full-state and temporal-change prediction with 128 foresight tokens per scene on NAVSIM v1 (SFT PDMS).}
    \label{tab:paired_seeds}
    \small
    \setlength{\tabcolsep}{8pt}
    \renewcommand{\arraystretch}{1.08}
    \begin{tabular}{@{}lrrr@{}}
        \toprule
        Training seed & Full state (128)$\uparrow$ & Predicted change (128)$\uparrow$ & $\Delta$ PDMS \\
        \midrule
        42 & 88.20 & \textbf{88.53} & $+0.33$ \\
        137 & 88.01 & \textbf{88.48} & $+0.47$ \\
        829 & 88.08 & \textbf{88.49} & $+0.41$ \\
        \midrule
        Mean $\pm$ SD & $88.10 \pm 0.10$ & $\mathbf{88.50 \pm 0.03}$ & $+0.40 \pm 0.07$ \\
        \bottomrule
    \end{tabular}
\end{table}

\begin{table}[H]
    \centering
    \caption{Denoising-step sweep comparing full-state and temporal-change prediction with 128 foresight tokens per scene on NAVSIM v1 (SFT PDMS). The 10-step row corresponds to the seed-42 reference in Table~\ref{tab:temporal_ablation}.}
    \label{tab:denoising_steps}
    \small
    \setlength{\tabcolsep}{8pt}
    \renewcommand{\arraystretch}{1.08}
    \begin{tabular}{@{}lrrr@{}}
        \toprule
        Denoising steps & Full state (128)$\uparrow$ & Predicted change (128)$\uparrow$ & $\Delta$ PDMS \\
        \midrule
        1 & 87.99 & \textbf{88.49} & $+0.50$ \\
        2 & 88.08 & \textbf{88.47} & $+0.39$ \\
        5 & 88.11 & \textbf{88.52} & $+0.41$ \\
        10 & 88.20 & \textbf{88.53} & $+0.33$ \\
        \bottomrule
    \end{tabular}
\end{table}

\end{document}

%% file: math_commands.tex
\usepackage{amsmath,amsfonts,bm}

\def\eqref#1{equation~\ref{#1}}

\def\1{\bm{1}}

\DeclareMathAlphabet{\mathsfit}{\encodingdefault}{\sfdefault}{m}{sl}
\SetMathAlphabet{\mathsfit}{bold}{\encodingdefault}{\sfdefault}{bx}{n}

